\documentclass[10pt,twocolumn,letterpaper]{article}

\usepackage[pagenumbers]{cvpr} 

\definecolor{cvprblue}{rgb}{0.21,0.49,0.74}
\usepackage[pagebackref,breaklinks,colorlinks,allcolors=cvprblue]{hyperref}
\usepackage{multirow}
\usepackage{booktabs}
\usepackage{colortbl}
\usepackage{array}
\usepackage{float}
\usepackage{microtype}

\def\confName{CVPR}
\def\confYear{2027}

\title{JPT-Pruner: Joint Patch-Token Pruning for Vision-Language-Action Models}

\author{Zhengxin Li \quad Chongzhen Tian \quad Hui Yuan \quad Longyue Qian \quad Tao Zhou \quad Jinglin Zhang\\
Shandong University
}

\begin{document}
\maketitle
\begin{abstract}
Visual pruning in vision-language-action (VLA) models faces a trade-off: pruning patches before the visual encoder (VE) reduces encoding cost but causes information loss, whereas pruning tokens before the large language model (LLM) better preserves task performance but leaves VE computation unchanged. To balance these trade-offs, we propose JPT-Pruner, a training-free framework that jointly prunes patches before the VE and tokens before the LLM using independent retention budgets, without modifying the VLA architecture. Specifically, we use the LLM attention maps from the previous observation to predict the patch and token importance maps of the current observation through inter-observation visual matching. The predicted importance maps guide both patch and token pruning without extra full-token inference passes. On four LIBERO suites with $\pi_{0.5}$, JPT-Pruner (token-only) saves 51.73\% of average per-episode FLOPs with a success rate (SR) drop of only 0.02 percentage points; JPT-Pruner (patch-only) achieves the lowest VE cost; and JPT-Pruner (joint) nearly halves the unpruned model's VE cost with an SR drop of 0.40 percentage points. Latency measurements confirm full-pipeline speedups. Further evaluations on OpenVLA-OFT and a real robotic platform support the applicability of our method across models and in real-world settings. Code will be publicly released.
\end{abstract}
    
\section{Introduction}
\label{sec:introduction}

Recent advances in vision-language models (VLMs) have accelerated their extension to robotic control, with Vision-Language-Action (VLA) models emerging as an important direction toward general-purpose robot control~\cite{openvla,pi0,pi05}. However, VLA models incur substantial inference cost from processing large numbers of visual tokens~\cite{vlacache,vlapruner}. Meanwhile, robotic visual observations often contain substantial task-irrelevant content, such as background regions and unrelated objects, causing unnecessary computation on redundant visual tokens. This redundancy naturally motivates visual pruning, which aims to reduce the number of input visual patches and tokens while preserving task-relevant information, thereby lowering the inference cost of VLA models.

\begin{figure}[t]
\centering
\includegraphics[width=0.98\columnwidth]{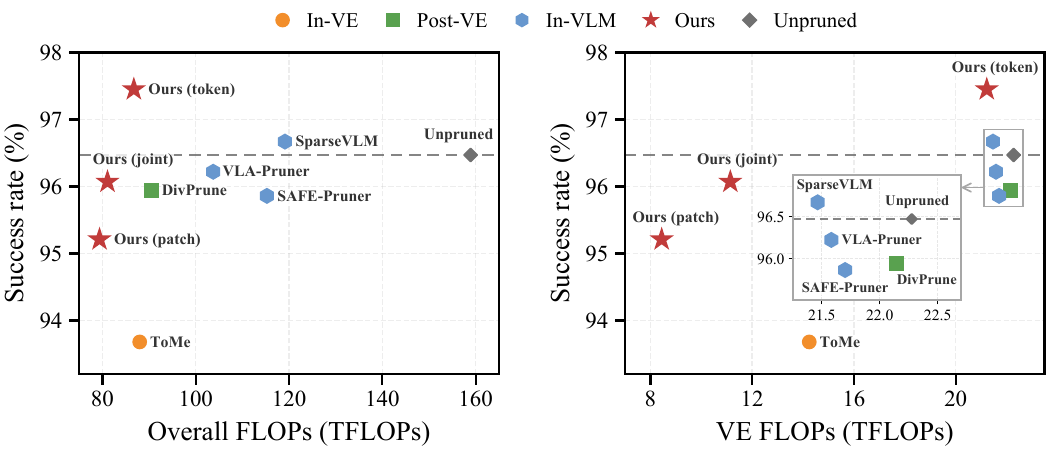}
\caption{Efficiency-performance trade-offs on $\pi_{0.5}$ with 96 retained visual tokens per view. Success rate is plotted against overall (left) and vision-encoder (right) FLOPs per episode.}
\label{fig:points}
\end{figure}

The VLM backbone in these VLA models includes a vision encoder (VE) and a large language model (LLM). Visual pruning can be applied at different stages of the VLA inference pipeline, including patch pruning before the VE~\cite{dynavit}, token pruning inside the VE~\cite{tome}, token pruning after the VE~\cite{fastervlm}, and token pruning inside the LLM~\cite{fastv}. Earlier pruning generally saves more computation but risks larger performance drops, whereas later pruning better preserves task performance with smaller computational savings. Pruning before or within the VE can reduce the computation of both the VE and LLM, which is particularly beneficial for edge-cloud robotic systems with resource-constrained edge devices~\cite{distributedvlm,last}. However, pruning inside the VE or LLM usually requires architecture-specific modifications, increasing deployment complexity. Based on these trade-offs, we propose JPT-Pruner, a training-free joint patch-token pruning framework that performs patch pruning before the VE and token pruning after it, reducing computation in both the VE and LLM without architectural changes.

After we determine where to prune, another key question is how to identify which patches or tokens should be retained~\cite{kong2025token}. Existing methods guide pruning using visual saliency~\cite{dynavit}, feature similarity~\cite{divprune}, or VE attention maps~\cite{fastervlm}. However, these signals may not reliably reflect task relevance during multimodal reasoning~\cite{last}. In contrast, LLM attention maps can capture task-relevant information, making them natural task-aware signals for visual pruning. As both our pruning stages occur before the current LLM inference, the current LLM attention maps are not yet available. We therefore use the previous importance maps derived from the previous LLM attention maps to guide patch and token pruning, leveraging temporal continuity between observations~\cite{vlacache,specprune}, where ``previous'' refers to the immediately preceding observation. However, robot, object, or camera motion and task progression can make the previous importance maps less reliable for the current pruning.

To address these challenges, we design an inter-observation importance map prediction mechanism. We first fill in the importance scores missing due to pruning in the previous observation, obtaining completed importance maps. Then, to account for spatial shifts, we match patches and tokens between consecutive observations based on similarity and use the matching relationship and completed importance maps to obtain the predicted importance maps, which are then used to guide patch and token pruning. After each LLM inference, the LLM attention maps are updated and stored for the subsequent pruning.

Experiments on four LIBERO~\cite{libero} suites with $\pi_{0.5}$~\cite{pi05} and OpenVLA-OFT~\cite{openvlaoft} show favorable trade-offs between task performance and computational savings. On $\pi_{0.5}$, JPT-Pruner (token-only) achieves the highest mean success rate among the evaluated pruning methods at the same retained-token budgets (see Fig.~\ref{fig:points}). Latency measurements on $\pi_{0.5}$ also show practical inference speedups. We further validate our method on a real robotic platform, indicating its effectiveness and deployment feasibility in real-world environments. Our main contributions are shown as follows.

\begin{itemize}
    \item We propose JPT-Pruner, a training-free joint patch-token pruning framework for VLA models, performing patch pruning before the VE and token pruning after it. The framework avoids architecture-specific modifications and supports flexible efficiency-performance trade-offs.

    \item We propose an inter-observation importance map prediction mechanism that uses the previous LLM attention maps to predict the importance maps of the current patches and tokens. The cached attention maps are refreshed after each LLM inference to adapt pruning as the task progresses.

    \item Experiments on $\pi_{0.5}$ across all four LIBERO task suites show strong efficiency-performance trade-offs. Additional evaluations on OpenVLA-OFT and a real robotic platform support the applicability of our method across different VLA models and in real-world settings.
\end{itemize}
\section{Related Work}
\label{sec:relatedwork}

\subsection{Single-Observation Visual Pruning}
Single-observation visual pruning methods can be categorized by their pruning locations along the vision-language inference pipeline. Pre-VE methods such as Dyna-ViT~\cite{dynavit} discard input patches before visual encoding, reducing computation in both the VE and LLM but relying on limited information for pruning. In-VE methods such as ToMe~\cite{tome}, QuietPrune~\cite{quietprune}, and SCoRe~\cite{score} merge or prune intermediate visual tokens, while post-VE methods such as FasterVLM~\cite{fastervlm}, VisionZip~\cite{visionzip}, DivPrune~\cite{divprune}, and LLaVA-PruMerge~\cite{llavaprumerge} prune encoded tokens before LLM inference. The In-VE methods can reduce part of the VE computation but require VE modification, whereas the post-VE methods use richer visual representations but cannot reduce VE computation. 

In-LLM methods either perform one-shot pruning at an early layer (e.g., FastV~\cite{fastv} and PACT~\cite{pact}) or progressively prune tokens across multiple layers (e.g., SparseVLM~\cite{sparsevlm}, ATP-LLaVA~\cite{atpllava}, and V2Drop~\cite{v2drop}). Hybrid methods such as MustDrop~\cite{mustdrop} combine in-VE and in-LLM pruning, reducing computation across both modules while requiring modifications to both.

Efficient VE inference is particularly important in edge-cloud systems, where visual encoding is often performed on resource-constrained edge devices before visual representations are transmitted to the cloud~\cite{distributedvlm,prosemcom,last}. However, aggressive pre-VE pruning discards substantial visual information before encoding. We therefore combine pre-VE patch pruning with post-VE token pruning, shifting part of the pruning budget to semantically richer visual tokens and enabling flexible efficiency-performance trade-offs without modifying either the VE or LLM.

\begin{figure*}[t]
\centering
\includegraphics[width=1\textwidth]{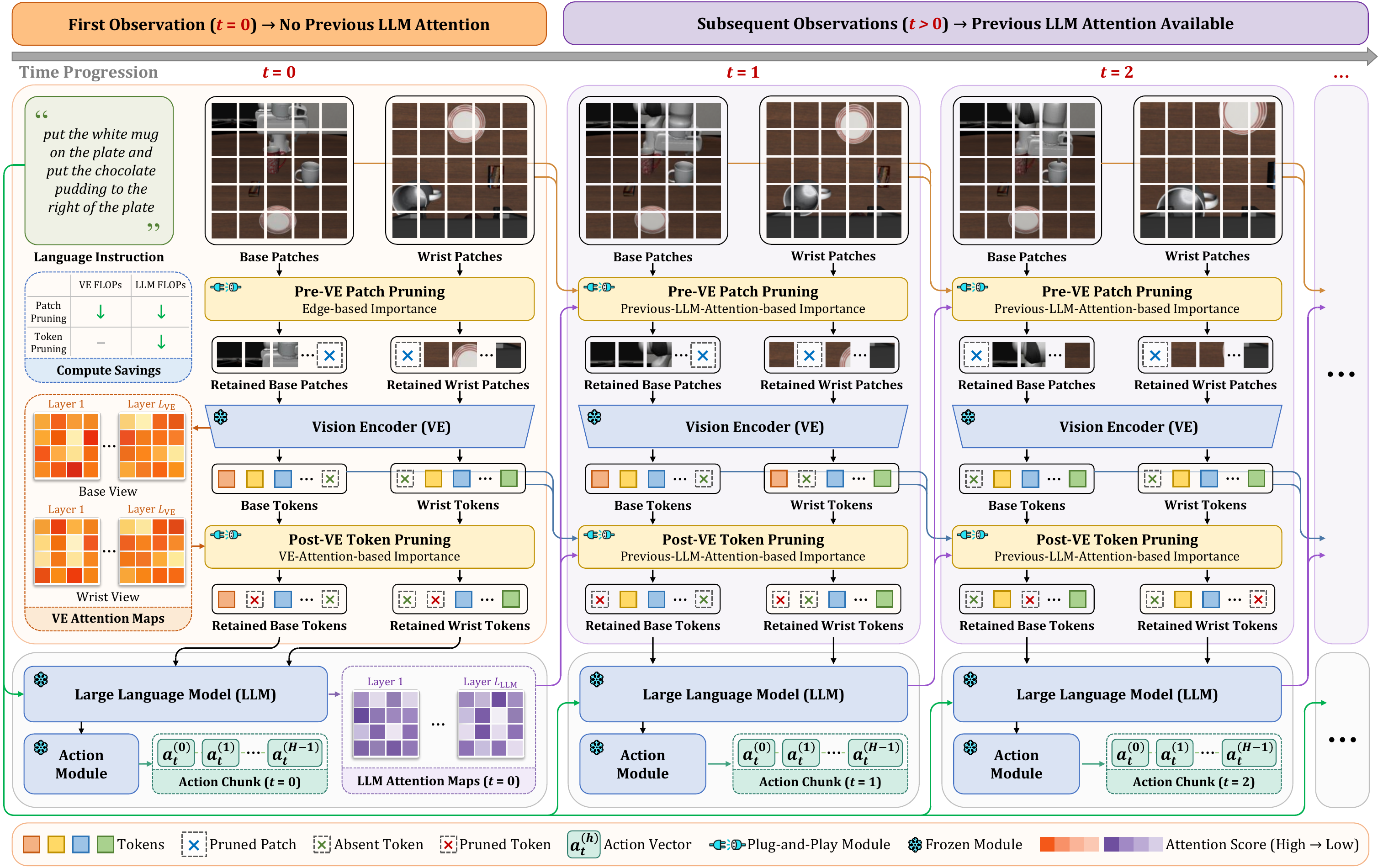}
\caption{Overview of JPT-Pruner. At \(t=0\), patch importance maps and token importance scores are initialized from image edge cues and VE attention, respectively; at \(t>0\), both are predicted using the current visual inputs and the attention maps cached from the previous observation. Orange, blue, and purple temporal connections denote cached image patches, encoded visual tokens before Post-VE token pruning, and LLM attention maps, respectively.}
\label{fig:framework}
\end{figure*}

\subsection{Temporal Visual Pruning}
Beyond single-observation pruning, recent temporal VLA pruning methods exploit information across observations. VLA-Pruner~\cite{vlapruner} combines the current prefill attention with temporally smoothed historical attention to guide visual token pruning at an early LLM layer. SpecPrune-VLA~\cite{specprune} performs action-level pruning by combining token importance from the middle and deep layers of the previous inference with early-layer importance from the current inference. It further prunes tokens across LLM layers using importance accumulated during the current inference. TADP~\cite{tadp} estimates and caches token importance at an early LLM layer and reuses the cached importance across temporally consistent observations to guide visual token pruning. 

These methods reuse or combine historical importance without explicitly transferring it to spatially shifted current tokens through inter-observation matching. This limitation would have a particularly negative impact on modern VLA policies that often use wrist-view observations and action chunking, such as OpenVLA-OFT~\cite{openvlaoft}, $\pi_0$/$\pi_{0.5}$~\cite{pi0,pi05}, and RDT-1B~\cite{rdt1b}, where robot, object, or camera motion can shift task-relevant visual tokens across spatial locations. Moreover, these methods still require partial LLM inference on the current observation to obtain task-aware pruning signals, limiting overall computational savings.

SAFE-Pruner~\cite{safepruner} further handles spatial shifts by matching the current visual tokens with those from a previous key observation to predict deep-layer token importance scores. However, its pruning decision still requires the current early-layer LLM attention maps, and a new key observation requires full-token inference through all LLM layers.

These limitations motivate an inter-observation importance map prediction mechanism, which predicts the current patch importance before the VE and the current token importance before the LLM. Our approach requires neither the current early-layer LLM attention maps nor key observations, while refreshing the cached LLM attention maps after each LLM inference to adapt pruning as the task progresses.
\section{Method}
\label{sec:method}

This section presents JPT-Pruner, starting with the overall framework in Sec.~\ref{sec:framework} and first-observation pruning in Sec.~\ref{sec:first_pruning}. The subsequent-observation pruning is then described in Sec.~\ref{sec:subsequent_pruning}, including previous importance map construction and inter-observation importance map prediction.

\subsection{Joint Patch-Token Pruning Framework}
\label{sec:framework}

As illustrated in Fig.~\ref{fig:framework}, given a language instruction and a temporal sequence of multi-view visual observations, our framework jointly performs Pre-VE patch pruning and Post-VE token pruning for each observation. At observation step \(t\), the multi-view visual observation is denoted by \(\mathcal{O}_t=\{\mathbf{X}_t^v\mid v\in\mathcal{V}\}\), where \(\mathcal{V}=\{v_{\mathrm{b}},v_{\mathrm{w}}\}\) contains the base and wrist views, and \(\mathbf{X}_t^v\) is the image from view \(v\). Each image is divided into \(N\) non-overlapping raw image patches, denoted by \(\mathcal{P}_t^v=\{\mathbf{P}_{t,i}^v\}_{i=1}^{N}\), where \(\mathbf{P}_{t,i}^v\) is the \(i\)-th patch from view \(v\). Pre-VE patch pruning selects a subset of raw image patches, \(\widehat{\mathcal{P}}_t^v\subseteq\mathcal{P}_t^v\), where \(\lvert\widehat{\mathcal{P}}_t^v\rvert=K_{\mathrm{P}}\) and \(K_{\mathrm{P}}\) is the number of patches retained from each view. The retained patches are processed by the VE using the positional embeddings associated with their original patch-grid locations, producing \(K_{\mathrm{P}}\) visual tokens, denoted by \(\mathbf{Z}_t^v\). Post-VE token pruning then selects \(K_{\mathrm{T}}\) visual tokens from \(\mathbf{Z}_t^v\), yielding \(\widehat{\mathbf{Z}}_t^v\), where \(K_{\mathrm{T}}\leq K_{\mathrm{P}}\leq N\). Both \(K_{\mathrm{P}}\) and \(K_{\mathrm{T}}\) apply to each valid view.

\noindent\textbf{First observation.}
At \(t=0\), previous LLM attention maps are unavailable. Pre-VE patch pruning therefore uses edge-based importance \(\mathbf{E}_0^{v,\mathrm{P}}\) to select \(\widehat{\mathcal{P}}_0^v\) (see Sec.~\ref{sec:first_pruning}). The VE then encodes \(\widehat{\mathcal{P}}_0^v\) into \(\mathbf{Z}_0^v\) and produces the VE attention maps. Post-VE token pruning then uses the importance scores \(\boldsymbol{s}_0^{v,\mathrm{T}}\) derived from the VE attention maps to select \(\widehat{\mathbf{Z}}_0^v\), which is then processed together with the language tokens by the LLM. The action module then predicts an action chunk based on the output of the LLM. We denote the LLM attention maps produced at observation step \(t\) by \(\mathcal{A}_t^{\mathrm{LLM}}\). After this inference, the patches \(\mathcal{P}_0^v\), the tokens \(\mathbf{Z}_0^v\) with their original patch-grid indices, and \(\mathcal{A}_0^{\mathrm{LLM}}\) are cached.

\noindent\textbf{Subsequent observations (\(t>0\)).}
The patches \(\mathcal{P}_{t-1}^v\), the tokens \(\mathbf{Z}_{t-1}^v\) with their original patch-grid indices, and the attention maps \(\mathcal{A}_{t-1}^{\mathrm{LLM}}\) are available, whereas \(\mathcal{A}_t^{\mathrm{LLM}}\) remain unavailable before the current LLM inference. We first derive the previous importance scores from \(\mathcal{A}_{t-1}^{\mathrm{LLM}}\) and scatter them to their original patch-grid positions, forming sparse importance maps \(\mathbf{S}_{t-1}^{v,\mathrm{sparse}}\). However, some scores in \(\mathbf{S}_{t-1}^{v,\mathrm{sparse}}\) are missing due to previous pruning. We therefore fill in these scores to obtain the completed importance maps \(\mathbf{S}_{t-1}^{v}\), which are then used to derive the predicted importance maps through inter-observation matching.

Specifically, for Pre-VE patch pruning, we match the current patches \(\mathcal{P}_t^v\) with the previous patches \(\mathcal{P}_{t-1}^v\) in image space, and then use the matching relationship and the completed importance maps \(\mathbf{S}_{t-1}^{v}\) to obtain the predicted patch importance maps \(\mathbf{S}_t^{v,\mathrm{P}}\) and select \(\widehat{\mathcal{P}}_t^v\) accordingly. After the VE encodes the retained patches into \(\mathbf{Z}_t^v\), we follow a similar procedure for Post-VE token pruning in feature space, matching \(\mathbf{Z}_t^v\) with \(\mathbf{Z}_{t-1}^v\) and using the matching relationship and \(\mathbf{S}_{t-1}^{v}\) to obtain the predicted token importance maps \(\mathbf{S}_t^{v,\mathrm{T}}\) and select \(\widehat{\mathbf{Z}}_t^v\) accordingly. Then, these tokens are used for LLM inference and action prediction. After each inference, the cache is updated with the patches \(\mathcal{P}_t^v\), the tokens \(\mathbf{Z}_t^v\) with their original patch-grid indices, and \(\mathcal{A}_t^{\mathrm{LLM}}\).

Together, Pre-VE patch pruning reduces computation in both the VE and LLM, while Post-VE token pruning further reduces LLM computation. Neither stage requires architectural changes, the current LLM attention maps, or a full-token key observation.

\subsection{First-Observation Pruning}
\label{sec:first_pruning}

\noindent\textbf{Edge-based patch importance.}
Before visual encoding, only the raw image is available for importance estimation. We therefore use local edge scores to identify structural regions such as object boundaries without requiring additional training. Specifically, we first convert the image to grayscale and apply Gaussian smoothing~\cite{lindeberg1994scale} to reduce local noise. Let \(\mathbf{Y}_t^v=\mathcal{G}(\Phi(\mathbf{X}_t^v))\) denote the resulting image, where \(\Phi\) and \(\mathcal{G}\) represent grayscale conversion and Gaussian smoothing, respectively. We then compute its horizontal and vertical gradients using the Scharr kernel~\cite{scharr2000}. Since large gradient responses are concentrated on narrow object boundaries, we apply an average filter \(\mathcal{B}\) to spread them to neighboring regions. The resulting pixel-level edge-score map is
\begin{equation}
\mathbf{E}_t^v
=
\mathcal{B}\!\left(
\sqrt{
\left(\mathbf{K}_x \ast \mathbf{Y}_t^v\right)^2
+
\left(\mathbf{K}_y \ast \mathbf{Y}_t^v\right)^2
}
\right),
\label{eq:edge_map}
\end{equation}
where \(\mathbf{K}_x\) and \(\mathbf{K}_y\) are the horizontal and vertical Scharr kernels, and \(\ast\) denotes convolution. This filtering reduces the risk of retaining only object contours while discarding nearby object regions that may still be useful for manipulation. Finally, we partition \(\mathbf{E}_t^v\) using the patch grid, average the pixel-level scores within each patch, and apply min-max normalization~\cite{han2011datamining} independently to each view:
\begin{equation}
\mathbf{E}_t^{v,\mathrm{P}}
=
\operatorname{Norm}\!\left(
\operatorname{Pool}(\mathbf{E}_t^v)
\right),
\label{eq:patch_edge_scores}
\end{equation}
where \(\mathbf{E}_t^{v,\mathrm{P}}\) denotes the patch-level edge score map, \(\operatorname{Pool}(\cdot)\) denotes patch-wise averaging and \(\operatorname{Norm}(\cdot)\) denotes min-max normalization within each view. At \(t=0\), the \(K_{\mathrm{P}}\) patches with the highest scores in \(\mathbf{E}_t^{v,\mathrm{P}}\) form \(\widehat{\mathcal{P}}_0^v\).

\noindent\textbf{VE-attention-based token importance.} When encoding \(\widehat{\mathcal{P}}_0^v\) into \(\mathbf{Z}_0^v\), the VE produces one attention map for each attention head in each layer. We first average these maps across heads to reduce head-specific noise and then across layers to avoid relying on any single layer. In the resulting attention map, each column records the attention received by one visual token from all visual tokens. Therefore, we average each column to obtain the  token importance scores and apply min-max normalization within each view.

Because VE attention scores are not conditioned on the language instruction, visually salient objects can dominate the importance scores even when other objects are relevant to the task. Deterministic Top-\(K\) selection may therefore concentrate the token budget on salient objects, potentially discarding task-relevant information elsewhere. We thus use Gumbel-Top-\(K\) sampling~\cite{gumbeltopk}, which adds noise to the importance scores before selection, giving lower-scoring tokens a chance to be retained. Let \(\boldsymbol{s}_0^{v,\mathrm{T}}\) denote the normalized importance scores of the tokens in \(\mathbf{Z}_0^v\), and let \(\boldsymbol{g}\) be an equally sized vector of independently sampled standard Gumbel variables. The retained-token indices are
\begin{equation}
\mathcal{I}_0^v
=
\operatorname{TopK}_{K_{\mathrm{T}}}
\left(
\boldsymbol{s}_0^{v,\mathrm{T}}
+
\tau^{\mathrm{T}}\boldsymbol{g}
\right),
\label{eq:gumbel_topk}
\end{equation}
where \(\operatorname{TopK}_{K_{\mathrm T}}\) returns the indices of the \(K_{\mathrm T}\) largest entries, and \(\tau^{\mathrm T}\) is the token-sampling temperature controlling the noise strength. The selected tokens form \(\widehat{\mathbf{Z}}_0^v\).

\begin{figure*}[t]
\centering
\includegraphics[width=0.99\textwidth]{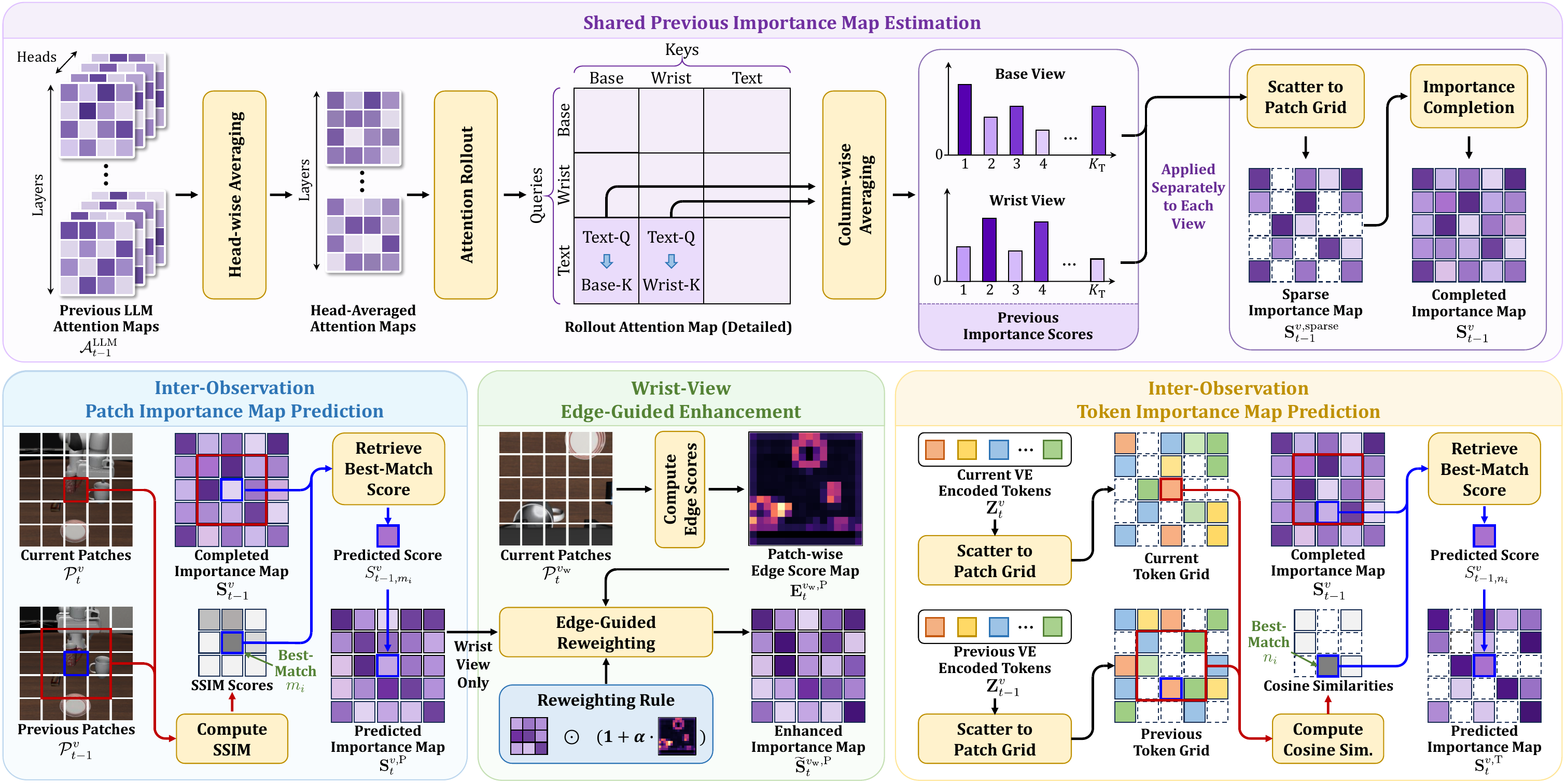}
\caption{Previous importance estimation and inter-observation importance prediction. Top: Previous LLM attention maps yield completed importance maps. Bottom: inter-observation matching predicts the current patch and token importance maps, with edge-guided enhancement for the wrist view.}

\label{fig:prediction}
\end{figure*}

\subsection{Subsequent-Observation Pruning}
\label{sec:subsequent_pruning}

\subsubsection{Previous Importance Map Estimation}
\label{sec:historical_importance}

As shown in the top part of Fig.~\ref{fig:prediction}, we first average the previous LLM attention maps across heads within each LLM layer. To account for information propagation across LLM layers, we apply attention rollout~\cite{abnar2020quantifying} over the last \(L\) LLM layers rather than averaging attention maps as in the VE. The rollout depth analysis is provided in supplementary Sec.~\ref{sec:supp_rollout}. For each view \(v\), we compute the previous importance scores from the rollout attention map by averaging the attention from all language tokens to each visual token retained in the previous observation.

However, these scores correspond only to retained visual tokens and thus cover only a subset of the original 2D patch grid. To obtain a complete spatial reference, we first scatter them to their original positions using the cached patch-grid indices, producing sparse importance maps \(\mathbf{S}_{t-1}^{v,\mathrm{sparse}}\). Then, we fill in each missing score using a weighted average of neighboring known scores, leaving the known scores unchanged. Completion weights and normalization are given in supplementary Sec.~\ref{sec:supp_implementation}. Finally, the resulting importance maps are min-max normalized within each view to obtain the completed importance maps \(\mathbf{S}_{t-1}^v\).

\subsubsection{Inter-Observation Importance Map Prediction}
\label{sec:prediction}

As illustrated in the bottom part of Fig.~\ref{fig:prediction}, we predict the current patch and token importance by transferring \(\mathbf{S}_{t-1}^v\) through inter-observation correspondences.

\noindent\textbf{Inter-observation patch importance map prediction.}
Between consecutive observations, the same object is expected to remain within a nearby image region. For each patch \(\mathbf{P}_{t,i}^v\), we search a local window centered at the same position in the previous patch grid, with candidate indices denoted by \(\mathcal{N}(i)\). The window configuration and boundary handling are described in supplementary Sec.~\ref{sec:supp_implementation}. The best-matching position according to structural similarity (SSIM)~\cite{wang2004image} is
\begin{equation}
m_i
=
\underset{j\in\mathcal{N}(i)}{\arg\max}\;
\operatorname{SSIM}\!\left(
\mathbf{P}_{t,i}^{v},
\mathbf{P}_{t-1,j}^{v}
\right).
\label{eq:patch_correspondence}
\end{equation}
The importance score \(S_{t-1,m_i}^{v}\) at the matched position \(m_i\) is then assigned to the current patch \(\mathbf{P}_{t,i}^{v}\). Repeating this procedure for all the current patches produces the predicted patch importance maps \(\mathbf{S}_t^{v,\mathrm{P}}\).

\noindent\textbf{Wrist-view edge-guided enhancement.}
Because the wrist camera moves with the manipulator, the wrist view \(v_{\mathrm{w}}\) undergoes larger inter-observation changes than those in the base view. We therefore use the current patch-level edge score map \(\mathbf{E}_t^{v_w,\mathrm{P}}\) defined in Eq.~\ref{eq:patch_edge_scores} to enhance \(\mathbf{S}_t^{v_{\mathrm{w}},\mathrm{P}}\), obtaining 
\begin{equation}
\widetilde{\mathbf{S}}_t^{v_{\mathrm{w}},\mathrm{P}}
=
\mathbf{S}_t^{v_{\mathrm{w}},\mathrm{P}}
\odot
\left(
1+\alpha\mathbf{E}_t^{v_w,\mathrm{P}}
\right),
\label{eq:wrist_edge_reweighting}
\end{equation}
where \(\odot\) denotes the Hadamard product and \(\alpha\) controls the contribution of the current patch-level edge scores. We set \(\alpha=1\) based on the sweep in supplementary Sec.~\ref{sec:supp_wrist}. For the base view \(v_{\mathrm{b}}\), we directly use the predicted importance map \(\mathbf{S}_t^{v_{\mathrm{b}},\mathrm{P}}\). The resulting patch scores are then min-max normalized within each view.

\begin{table*}[!t]
\centering
\caption{Comparison on $\pi_{0.5}$ across three retained-token budgets. $F_{\mathrm{PR}}$: pruning GFLOPs; $F_{\mathrm{VE}}$: VE GFLOPs, both averaged per episode; $S_{\mathrm{all}}$: overall FLOPs saving relative to the unpruned model; SR: mean success rate. The unpruned reference retains 256 tokens per view, with $F_{\mathrm{VE}}=22276.26$ and $\mathrm{SR}=96.47\%$. Patch-only pruning uses $K_{\mathrm P}=K_{\mathrm T}$, and token-only pruning uses $K_{\mathrm P}=256$. For joint pruning, $(K_{\mathrm P},K_{\mathrm T})$ is $(192,128)$, $(128,96)$, or $(128,64)$, respectively. Best and second-best values are bold and underlined, respectively.}
\label{tab:main_comparison}
\scriptsize
\renewcommand{\arraystretch}{1.2}
\begin{tabular*}{\textwidth}{@{\extracolsep{\fill}}l*{3}{cccc}@{}}
\toprule
\multirow{2}{*}{Method}
& \multicolumn{4}{c}{$K_{\mathrm T}=128$}
& \multicolumn{4}{c}{$K_{\mathrm T}=96$}
& \multicolumn{4}{c}{$K_{\mathrm T}=64$} \\
\cmidrule(lr){2-5}\cmidrule(lr){6-9}\cmidrule(l){10-13}
& $F_{\mathrm{PR}}\downarrow$ & $F_{\mathrm{VE}}\downarrow$ & $S_{\mathrm{all}}\uparrow$ & SR $\uparrow$
& $F_{\mathrm{PR}}\downarrow$ & $F_{\mathrm{VE}}\downarrow$ & $S_{\mathrm{all}}\uparrow$ & SR $\uparrow$
& $F_{\mathrm{PR}}\downarrow$ & $F_{\mathrm{VE}}\downarrow$ & $S_{\mathrm{all}}\uparrow$ & SR $\uparrow$ \\
\midrule
Random
& \textbf{0.00} & 22989.64 & 32.18\% & 95.89\%
& \textbf{0.00} & 23656.94 & 39.16\% & 94.83\%
& \textbf{0.00} & 26543.79 & 41.71\% & 88.05\% \\
Uniform
& \textbf{0.00} & 22784.74 & 32.78\% & 96.13\%
& \textbf{0.00} & 24555.39 & 36.85\% & 90.40\%
& \textbf{0.00} & 28624.67 & 37.14\% & 81.11\% \\
FastV~\cite{fastv}
& \underline{0.07} & 21611.63 & 32.60\% & 96.27\%
& \underline{0.06} & 22203.36 & 38.21\% & 94.65\%
& \underline{0.05} & 25272.40 & 38.09\% & 85.10\% \\
ToMe~\cite{tome}
& 3.65 & \underline{14746.24} & 37.15\% & 95.18\%
& 4.18 & 14243.41 & 44.63\% & 93.68\%
& 4.71 & 14533.64 & 51.05\% & 89.88\% \\
SparseVLM~\cite{sparsevlm}
& 21.07 & 21432.47 & 20.93\% & 96.55\%
& 21.27 & 21463.80 & 25.04\% & \underline{96.67\%}
& 21.55 & 21538.16 & 29.12\% & \underline{96.28\%} \\
DivPrune~\cite{divprune}
& 27.07 & 21983.41 & 35.18\% & 95.89\%
& 27.25 & 22147.41 & 43.06\% & 95.94\%
& 27.62 & 22461.72 & 50.67\% & 95.50\% \\
VLA-Pruner~\cite{vlapruner}
& 23.97 & 21464.73 & 29.74\% & 96.51\%
& 24.11 & 21581.85 & 34.72\% & 96.22\%
& 24.41 & 21833.10 & 39.37\% & 95.74\% \\
SAFE-Pruner~\cite{safepruner}
& 26.01 & 21490.60 & 23.28\% & 96.31\%
& 26.24 & 21700.87 & 27.47\% & 95.86\%
& 26.86 & 22219.59 & 30.89\% & 94.59\% \\
\midrule
JPT-Pruner (patch-only)
& 1.21 & \textbf{11071.01} & \textbf{40.80\%} & 96.31\%
& 1.06 & \textbf{8443.64} & \textbf{50.05\%} & 95.21\%
& 1.08 & \textbf{6661.09} & \underline{53.08\%} & 81.84\% \\
JPT-Pruner (token-only)
& 9.53 & 21067.29 & \underline{37.84\%} & \textbf{97.41\%}
& 9.42 & 21219.43 & 45.42\% & \textbf{97.45\%}
& 9.64 & 21978.90 & 51.73\% & \textbf{96.45\%} \\
JPT-Pruner (joint)
& 8.16 & 16612.86 & 37.73\% & \underline{96.66\%}
& 5.76 & \underline{11141.93} & \underline{48.98\%} & 96.07\%
& 5.81 & \underline{11544.82} & \textbf{55.94\%} & 94.50\% \\
\bottomrule
\end{tabular*}
\end{table*}

Because the current scores inherit importance from the previous observation, deterministic Top-\(K\) may reinforce earlier selection patterns and overlook currently underestimated regions. We therefore apply Gumbel-Top-\(K\) sampling by adding \(\tau^{\mathrm{P}}\)-scaled Gumbel noise to the normalized patch scores and retaining the \(K_{\mathrm{P}}\) patches with the highest resulting scores, where \(\tau^{\mathrm{P}}\) denotes the patch-sampling temperature. The selected patches form \(\widehat{\mathcal{P}}_t^v\).

\noindent\textbf{Inter-observation token importance map prediction.}
After \(\widehat{\mathcal{P}}_t^v\) is encoded into \(\mathbf{Z}_t^v\), we scatter the current and cached tokens onto their original positions on the patch grid. Token importance prediction follows the same matching procedure as patch importance prediction but uses cosine similarity between encoded visual features instead of SSIM between image patches. Let \(\boldsymbol{z}_{t,i}^v\) denote the current token at grid position \(i\), and let \(\mathcal{C}(i)\) be the set of positions of cached tokens within the local window centered at \(i\) in the previous token grid. When \(\mathcal{C}(i)\) is nonempty, the best-matching position is
\begin{equation}
n_i
=
\underset{k\in\mathcal{C}(i)}{\arg\max}\;
\operatorname{sim}_{\mathrm{cos}}\!\left(
\boldsymbol{z}_{t,i}^v,
\boldsymbol{z}_{t-1,k}^v
\right),
\label{eq:token_correspondence}
\end{equation}
where \(\operatorname{sim}_{\mathrm{cos}}\) denotes cosine similarity~\cite{manning2008introduction} between encoded visual features. The importance score \(S_{t-1,n_i}^v\) at the matched position \(n_i\) is then assigned to the current token \(\boldsymbol{z}_{t,i}^v\). If \(\mathcal{C}(i)\) is empty, we instead assign the score \(S_{t-1,i}^v\) from the completed importance map \(\mathbf{S}_{t-1}^v\) at the same grid position \(i\).

Applying local matching, with same-position fallback only for empty neighborhoods, to all tokens in \(\mathbf{Z}_t^v\) produces the predicted token importance maps \(\mathbf{S}_t^{v,\mathrm{T}}\). After min-max normalization within each view, we apply Gumbel-Top-\(K\) sampling as defined in Eq.~\ref{eq:gumbel_topk} to the predicted token scores. The retained \(K_{\mathrm{T}}\) tokens form \(\widehat{\mathbf{Z}}_t^v\).

\section{Experiments}
\label{sec:experiment}

\subsection{Experimental Setup}
\label{sec:experimental_setup}

\noindent\textbf{Benchmarks and models.}
We conduct experiments on the Spatial, Object, Goal, and Long (LIBERO-10) suites of LIBERO~\cite{libero}. We select $\pi_{0.5}$~\cite{pi05} and OpenVLA-OFT~\cite{openvlaoft} as our base models, both of which use LIBERO-fine-tuned checkpoints without pruning-specific training. We test each task with 10 seeds (50 episodes per seed) and report mean success rate (SR) across all four suites.

\noindent\textbf{Baselines and pruning budgets.}
We compare against adapted implementations of Random, Uniform, FastV~\cite{fastv}, ToMe~\cite{tome}, SparseVLM~\cite{sparsevlm}, DivPrune~\cite{divprune}, VLA-Pruner~\cite{vlapruner}, and SAFE-Pruner~\cite{safepruner} on $\pi_{0.5}$. Each view initially contains 256 patches. The target budgets are set to $K_{\mathrm T}\in\{128,96,64\}$ retained visual tokens per view. Varying $K_{\mathrm P}$ at each fixed $K_{\mathrm T}$ yields three variants: JPT-Pruner (patch-only), JPT-Pruner (token-only), and JPT-Pruner (joint).

\noindent\textbf{Hardware and efficiency metrics.}
All simulation experiments run on a single NVIDIA GeForce RTX 5090 GPU. We report average per-episode pruning and vision-encoder costs as $F_{\mathrm{PR}}$ and $F_{\mathrm{VE}}$, respectively, in GFLOPs. $S_{\mathrm{all}}$ denotes the percentage reduction in average per-episode total FLOPs relative to the corresponding unpruned model, accounting for pruning, visual encoding, VLM processing, and action generation. For $\pi_{0.5}$, we also measure latency per model-inference call covering all four components. Latency measurement details are provided in supplementary Sec.~\ref{sec:supp_implementation}.

\subsection{Performance and Efficiency}
\label{sec:performance_efficiency}

\noindent\textbf{Comparison with baselines.} Table~\ref{tab:main_comparison} compares success rates and computational costs at three retained-token budgets. Our three variants offer complementary trade-offs between task performance and computational efficiency. JPT-Pruner (token-only) achieves the highest mean SR at all three budgets. At $K_{\mathrm T}=128$ and $96$, it achieves 97.41\% and 97.45\% SR, respectively, exceeding the unpruned SR of 96.47\%. Removing task-irrelevant visual information may explain this improvement. Even at $K_{\mathrm T}=64$, SR remains at 96.45\% with a 51.73\% FLOPs saving. At the same budget, it exceeds DivPrune by 0.95 percentage points in SR and 1.06 percentage points in overall FLOPs saving.

JPT-Pruner (patch-only) achieves the lowest $F_{\mathrm{VE}}$ at all three budgets and the highest overall FLOPs saving at $K_{\mathrm T}=128$ and $96$, reaching 40.80\% and 50.05\%, respectively. Its lower SR than that of JPT-Pruner (token-only) may reflect the loss of visual information before encoding. This limitation becomes pronounced with only 64 retained patches, where SR drops to 81.84\%.

At $K_{\mathrm T}=64$, JPT-Pruner (joint) retains 128 patches before encoding and achieves 94.50\% SR, outperforming JPT-Pruner (patch-only) by 12.66 percentage points in SR while providing greater overall FLOPs saving despite a higher VE cost. Compared with JPT-Pruner (token-only), it nearly halves $F_{\mathrm{VE}}$, with SR decreasing from 96.45\% to 94.50\%.

\begin{figure}[H]
    \centering
    \includegraphics[width=\columnwidth]{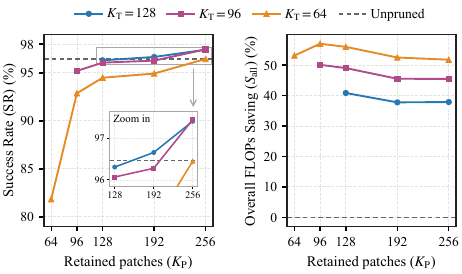}
    \caption{Patch-token budget trade-offs of JPT-Pruner on $\pi_{0.5}$. Success rate (left) and per-episode overall FLOPs saving (right) as $K_{\mathrm P}$ varies at fixed $K_{\mathrm T}$. Dashed lines indicate the unpruned reference (96.47\% SR and zero savings).}
    \label{fig:patch_token_budget}
\end{figure}

\noindent\textbf{Patch-token budget trade-off.} Fig.~\ref{fig:patch_token_budget} shows the effect of varying $K_{\mathrm P}$ at fixed $K_{\mathrm T}$ on SR and overall FLOPs saving. Retaining more patches improves SR, whereas retaining fewer patches generally yields greater overall FLOPs saving. However, reducing $K_{\mathrm P}$ from 96 to 64 at $K_{\mathrm T}=64$ lowers both SR and overall FLOPs saving. This configuration requires more observations per episode (see supplementary Sec.~\ref{sec:supp_observations}), offsetting part of the per-inference saving. Thus, more aggressive patch pruning does not necessarily improve episode-level efficiency.

\noindent\textbf{Inference efficiency.} We measure all configurations under the same hardware and runtime settings and report the latency results in Table~\ref{tab:inference_latency}. Our method achieves inference speedups of $1.32\times$--$1.38\times$, including pruning overhead. In particular, JPT-Pruner (token-only) at $(K_{\mathrm P},K_{\mathrm T})=(256,64)$ reduces latency from 57.83\,ms to 41.84\,ms while maintaining 96.45\% SR, nearly matching the unpruned model's 96.47\%. JPT-Pruner (joint) at $(128,96)$ achieves a $1.38\times$ speedup with 96.07\% SR. These results show that JPT-Pruner reduces FLOPs and accelerates the VLA pipeline.

\begin{table}[H]
\centering
\caption{Efficiency of JPT-Pruner on $\pi_{0.5}$. Latency includes pruning and VLA inference; $S_{\mathrm{all}}$ denotes overall FLOPs saving.}
\label{tab:inference_latency}
\scriptsize
\setlength{\tabcolsep}{2pt}
\renewcommand{\arraystretch}{1.08}
\begin{tabular*}{\columnwidth}{@{\extracolsep{\fill}}lcccccc@{}}
\toprule
Method & $K_{\mathrm P}$ & $K_{\mathrm T}$
& Latency (ms) $\downarrow$
& Speedup $\uparrow$
& $S_{\mathrm{all}} \uparrow$
& SR $\uparrow$ \\
\midrule
Unpruned
& 256 & 256 & 57.83 & 1.00$\times$ & 0.00\% & 96.47\% \\
JPT-Pruner (patch-only)
& 128 & 128 & 43.68 & 1.32$\times$ & 40.80\% & 96.31\% \\
JPT-Pruner (joint)
& 128 & 96 & 41.94 & 1.38$\times$ & 48.98\% & 96.07\% \\
JPT-Pruner (token-only)
& 256 & 64 & 41.84 & 1.38$\times$ & 51.73\% & 96.45\% \\
\bottomrule
\end{tabular*}
\end{table}

\noindent\textbf{Evaluation on OpenVLA-OFT.} To assess applicability beyond $\pi_{0.5}$, we further evaluated our method on OpenVLA-OFT, with results reported in Table~\ref{tab:openvla_oft}. JPT-Pruner (token-only) substantially reduces FLOPs with a small SR decrease relative to the unpruned model. Compared with JPT-Pruner (token-only), JPT-Pruner (joint) at $(K_{\mathrm P},K_{\mathrm T})=(128,96)$ further reduces VE computation and increases overall FLOPs saving to 52.45\%, with only a slight decrease in SR. These results support the applicability of our method to a second VLA model, preserving high success rates while reducing computation by roughly half. Further reducing $K_{\mathrm P}$ to 96 lowers SR to 90.80\% and per-episode overall FLOPs saving to 49.97\%, despite a lower VE cost. This shows that more aggressive patch pruning does not necessarily improve episode-level efficiency, as also shown in Table~\ref{tab:main_comparison}.

\begin{table}[H]
\centering
\caption{Results on OpenVLA-OFT. $F_{\mathrm{VE}}$ is the average VE cost in GFLOPs per episode; $S_{\mathrm{all}}$ denotes overall FLOPs saving.}
\label{tab:openvla_oft}
\scriptsize
\setlength{\tabcolsep}{2.5pt}
\renewcommand{\arraystretch}{1.08}
\begin{tabular*}{\columnwidth}{@{\extracolsep{\fill}}lccccc@{}}
\toprule
Method & $K_{\mathrm P}$ & $K_{\mathrm T}$
& $F_{\mathrm{VE}}\downarrow$
& $S_{\mathrm{all}}\uparrow$
& SR $\uparrow$ \\
\midrule
Unpruned
& 256 & 256 & 15187.21 & 0.00\% & 97.05\% \\
JPT-Pruner (token-only)
& 256 & 96 & 15925.58 & 48.39\% & 96.10\% \\
JPT-Pruner (joint)
& 128 & 96 & 8226.77 & 52.45\% & 95.95\% \\
JPT-Pruner (patch-only)
& 96 & 96 & 6800.70 & 49.97\% & 90.80\% \\
\bottomrule
\end{tabular*}
\end{table}

\subsection{Ablation Studies}
\label{sec:ablation}

\noindent\textbf{Component contributions.} To assess the contribution of each component (importance completion, inter-observation importance map prediction, Gumbel-Top-$K$ sampling, and wrist-view edge-guided enhancement), we disable one at a time in JPT-Pruner (token-only) and JPT-Pruner (patch-only) at fixed budgets, with results reported in Table~\ref{tab:component_ablation}. 

\begin{table}[H]
\centering
\caption{Component ablations of JPT-Pruner on $\pi_{0.5}$.
$F_{\mathrm{PR}}$: pruning GFLOPs per episode;
$N_{\mathrm{obs}}$: average number of observations per episode;
SR: success rate. Bold marks each group's best values.}
\label{tab:component_ablation}
\scriptsize
\setlength{\tabcolsep}{2.5pt}
\renewcommand{\arraystretch}{1.08}
\begin{tabular*}{\columnwidth}{@{\extracolsep{\fill}}lccc@{}}
\toprule
Setting & $F_{\mathrm{PR}} \downarrow$ & $N_{\mathrm{obs}}$ & SR $\uparrow$ \\
\midrule
\rowcolor[gray]{0.94}
\multicolumn{4}{c}{
    \textit{JPT-Pruner (token-only)}
    \quad $K_{\mathrm P}=256,\ K_{\mathrm T}=64$
} \\
\midrule[0.3pt]
Full                & 9.64          & \textbf{33.27} & \textbf{96.45\%} \\
w/o Completion      & 12.62         & 44.39          & 73.56\% \\
w/o Prediction        & \textbf{0.29} & 33.52          & 96.15\% \\
w/o Gumbel-Top-$K$ sampling & 9.81          & 33.87          & 95.38\% \\
\midrule[0.3pt]
\rowcolor[gray]{0.94}
\multicolumn{4}{c}{
    \textit{JPT-Pruner (patch-only)}
    \quad $K_{\mathrm P}=96,\ K_{\mathrm T}=96$
} \\
\midrule[0.3pt]
Full                       & 1.06          & \textbf{34.71} & \textbf{95.21\%} \\
w/o Completion             & 1.31          & 42.87          & 78.33\% \\
w/o Prediction               & \textbf{0.70} & 34.83          & 94.95\% \\
w/o Gumbel-Top-$K$ sampling        & 1.06          & 34.78          & 94.78\% \\
w/o Wrist-view enhancement & 0.88          & 34.91          & 94.75\% \\
\bottomrule
\end{tabular*}
\end{table}

Without importance completion, missing previous importance scores are set to zero. As a result, pruning tends to repeatedly retain previously selected regions and may fail to adapt when other regions become important, leading to substantial SR drops. 

Without inter-observation importance prediction, we use importance scores from the same grid positions in the completed importance map. This reduces pruning overhead $F_{\mathrm{PR}}$ but increases $N_{\mathrm{obs}}$ and lowers SR by 0.30 and 0.26 percentage points for JPT-Pruner (token-only) and JPT-Pruner (patch-only), respectively. Because objects remain stationary before interaction in LIBERO, importance scores from the previous observation can still be useful at the same grid positions, which may explain the small SR drops. We therefore test inter-observation prediction under repeated target relocation in Sec.~\ref{sec:real_world} (Inter-observation prediction ablation).

Gumbel-Top-$K$ sampling gives lower-scoring regions a chance to be retained, helping preserve useful information, whereas deterministic Top-$K$ may discard such information and lowers SR (temperature sweeps are shown in supplementary Secs.~\ref{sec:supp_patch_temperature} and~\ref{sec:supp_token_temperature}). Removing wrist-view enhancement also lowers SR for JPT-Pruner (patch-only), supporting the use of edge cues to refine importance scores.

\noindent\textbf{Refresh interval.} To examine the importance of timely cache updates, we vary the refresh interval and report the results in Table~\ref{tab:refresh_interval}. Less frequent refresh lowers SR across all tested configurations, with the largest drops occurring when refresh is disabled. As visual observations change, outdated cached information becomes less reliable for predicting the current importance maps. This supports updating the cache at each observation so pruning can respond to scene changes.

\begin{table}[H]
\centering
\caption{Effect of the refresh interval on SR. An interval of $r$ updates the cached information every $r$ observations. ``Never'' disables refresh after initialization, and ``--'' denotes untested settings.}
\label{tab:refresh_interval}
\scriptsize
\setlength{\tabcolsep}{2.5pt}
\renewcommand{\arraystretch}{1.08}
\begin{tabular*}{\columnwidth}{@{\extracolsep{\fill}}ccccccc@{}}
\toprule
\multirow{2}{*}{$K_{\mathrm P}$}
& \multirow{2}{*}{$K_{\mathrm T}$}
& \multicolumn{5}{c}{Refresh interval} \\
\cmidrule(lr){3-7}
& & 1 & 3 & 5 & 7 & Never \\
\midrule
96  & 96 & 95.21\% & 94.13\% & 93.17\% & 90.75\% & 80.62\% \\
256 & 64 & 96.45\% & 94.42\% & 93.37\% & 92.78\% & 90.42\% \\
128 & 96 & 96.07\% & --      & 95.40\% & --      & 91.07\% \\
\bottomrule
\end{tabular*}
\end{table}

\subsection{Real-World Evaluation}
\label{sec:real_world}

\noindent\textbf{Experimental setup.} We evaluate JPT-Pruner on a UFACTORY xArm 850 using base and wrist cameras, with $\pi_{0.5}$ running on an RTX 3090 Ti. For each task, we use the same fine-tuned checkpoint to compare the unpruned baseline with JPT-Pruner configured with per-view budgets $(K_{\mathrm P}, K_{\mathrm T})=(128,64)$. Hardware, demonstration collection, and fine-tuning are described in supplementary Sec.~\ref{sec:supp_real_world_setup}.

\begin{figure}[H]
    \centering
    \begin{subfigure}[t]{0.32\columnwidth}
        \centering
        \includegraphics[width=\linewidth]{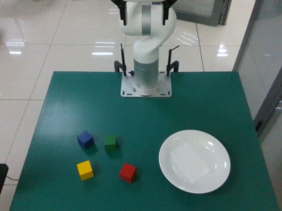}
        \caption{Static}
    \end{subfigure}\hfill
    \begin{subfigure}[t]{0.32\columnwidth}
        \centering
        \includegraphics[width=\linewidth]{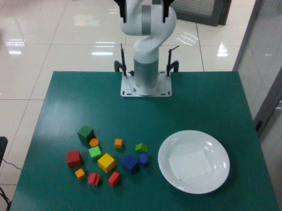}
        \caption{Cluttered}
    \end{subfigure}\hfill
    \begin{subfigure}[t]{0.32\columnwidth}
        \centering
        \includegraphics[width=\linewidth]{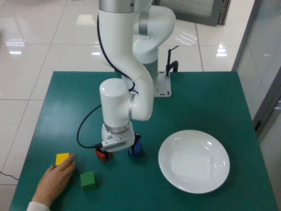}
        \caption{Relocation}
    \end{subfigure}
    \captionsetup{skip=5pt}
    \caption{Representative scenes for real-robot block placement.}
    \label{fig:real_world}
\end{figure}

\noindent\textbf{Performance and efficiency.} We evaluate yellow-block placement on a plate in static (four stationary blocks), cluttered (many stationary blocks of varying sizes), and relocation (target moved once before grasping) scenes (Fig.~\ref{fig:real_world}). Table~\ref{tab:real_world} shows that JPT-Pruner substantially reduces both VE and overall FLOPs and speeds up VLA inference while maintaining success rates close to the unpruned baseline.

\begin{table}[H]
\centering
\caption{Real-world results (unpruned $\to$ JPT-Pruner). Each method is evaluated over 50 episodes per scene. $F_{\mathrm{VE}}$, $S_{\mathrm{all}}$, and latency are computed using only successful episodes.}
\label{tab:real_world}
\scriptsize
\setlength{\tabcolsep}{2.5pt}
\renewcommand{\arraystretch}{1.08}
\begin{tabular*}{\columnwidth}{@{\extracolsep{\fill}}lcccc@{}}
\toprule
Scene & $F_{\mathrm{VE}}$ (TFLOPs) $\downarrow$ & $S_{\mathrm{all}} \uparrow$
      & Latency (ms) $\downarrow$ & SR $\uparrow$ \\
\midrule
Static     & $12.94\to6.01$ & 60.5\% & $176.9\to144.3$ & $100\%\to100\%$ \\
Cluttered  & $13.07\to6.42$ & 58.2\% & $177.3\to141.9$ & $96\%\to98\%$   \\
Relocation & $15.64\to7.04$ & 61.7\% & $176.1\to141.3$ & $98\%\to96\%$   \\
\bottomrule
\end{tabular*}
\end{table}

\noindent\textbf{Inter-observation prediction ablation.} We reuse the checkpoint and pruning budgets from the relocation task and move the target three times before grasping. Both settings refresh the cache at each observation. Without prediction, pruning reuses importance scores at the same grid positions in the previous observation. After the target moves, these scores may still favor its old location. Pruning can then discard patches or tokens that show the target, causing the VLA model to lose track of it. Prediction can transfer importance scores to the target's new location by matching patches and tokens across observations. As shown in Table~\ref{tab:real_world_prediction}, this substantially improves SR, with examples in supplementary Sec.~\ref{sec:supp_prediction_ablation}.

\begin{table}[H]
\centering
\caption{Prediction ablation with three target relocations. $N_{\mathrm{obs}}$ and latency are computed using only successful episodes.}
\label{tab:real_world_prediction}
\scriptsize
\setlength{\tabcolsep}{2.5pt}
\renewcommand{\arraystretch}{1.08}
\begin{tabular*}{\columnwidth}{@{\extracolsep{\fill}}lccc@{}}
\toprule
Prediction & $N_{\mathrm{obs}}$ $\downarrow$ & Latency (ms) $\downarrow$ & SR $\uparrow$ \\
\midrule
No  & 30.00 & 143.2 & 10\% (1/10)  \\
Yes & 26.50 & 143.5 & 100\% (10/10)\\
\bottomrule
\end{tabular*}
\end{table}

\section{Conclusion}
\label{sec:conclusion}

We presented JPT-Pruner, a training-free joint patch-token pruning framework for VLA models with independently configurable patch and token retention budgets, without modifying the VE or LLM in VLA models. To guide patch and token pruning, we complete missing previous importance scores, transfer them through inter-observation matching, and refresh the cache after each inference. Experiments on LIBERO with $\pi_{0.5}$ and OpenVLA-OFT show complementary trade-offs: token-only pruning best preserves task performance, patch-only pruning minimizes visual-encoding cost, while joint pruning balances both. Latency measurements confirm full-pipeline acceleration. Budget analysis shows that lower per-inference cost does not necessarily improve episode-level efficiency. Experiments on a real robotic platform further validate the effectiveness of JPT-Pruner.
\clearpage
{
    \small
    \bibliographystyle{ieeenat_fullname}
    \bibliography{main}
}

\clearpage
\setcounter{page}{1}
\maketitlesupplementary

\section{Implementation Details}
\label{sec:supp_implementation}

\noindent\textbf{Importance completion.} For each missing score, we compute a weighted sum over its $3\times3$ neighborhood, treating other missing scores as zero. We divide this sum by the total weight of neighbors with known scores. If no neighboring scores are known, we set the missing score to zero. The weight matrix \(\mathbf{W}\) is defined as
\begin{equation}
\mathbf{W} =
\begin{bmatrix}
0.25 & 0.5 & 0.25 \\
0.5 & 0 & 0.5 \\
0.25 & 0.5 & 0.25
\end{bmatrix}.
\end{equation}

\begin{figure}[H]
    \centering
    \begin{subfigure}[t]{0.45\linewidth}
        \centering
        \includegraphics[width=\linewidth,pagebox=cropbox,clip]{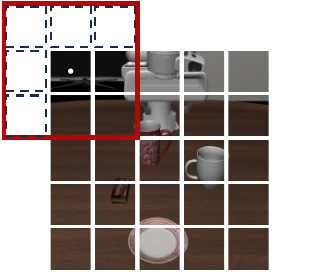}
        \caption{Patch Matching}
    \end{subfigure}\hfill
    \begin{subfigure}[t]{0.45\linewidth}
        \centering
        \includegraphics[width=\linewidth,pagebox=cropbox,clip]{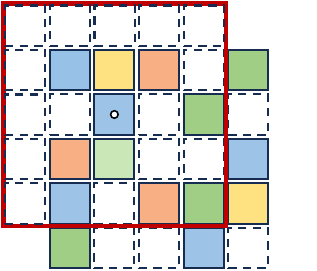}
        \caption{Token Matching}
    \end{subfigure}
    \captionsetup{skip=5pt}
    \caption{Red boxes and white dots mark search windows and their centers. In-grid dashed cells denote tokens absent due to patch pruning.}
    \label{fig:local_matching}
\end{figure}

\noindent\textbf{Local matching.} To match a patch or token in the current observation, we center a search window at the same grid position in the previous observation. In simulation, we use a $3 \times 3$ window for patches and a $5 \times 5$ window for tokens. Both skip out-of-grid positions within the window (see Fig.~\ref{fig:local_matching}).

\noindent\textbf{Inference latency.} For $\pi_{0.5}$, we measure wall-clock time from the start of each model inference call until the predicted action chunk is ready. This interval covers pruning, visual encoding, LLM processing, and action generation. We report the mean latency over the measured calls.

\section{Hyperparameter Analysis}
\label{sec:supp_hyperparameters}

We conduct all hyperparameter sweeps using $\pi_{0.5}$ on the four LIBERO task suites (Spatial, Object, Goal, and Long), varying one hyperparameter at a time. We report the mean success rate (SR) across the four suites. We use $(K_{\mathrm P}, K_{\mathrm T})=(256,64)$ for JPT-Pruner (token-only) and $(K_{\mathrm P}, K_{\mathrm T})=(96,96)$ for JPT-Pruner (patch-only). Bold marks the highest mean SR in each sweep.

\begin{figure*}[!t]
    \centering
    \includegraphics[width=0.95\textwidth,pagebox=cropbox,clip]{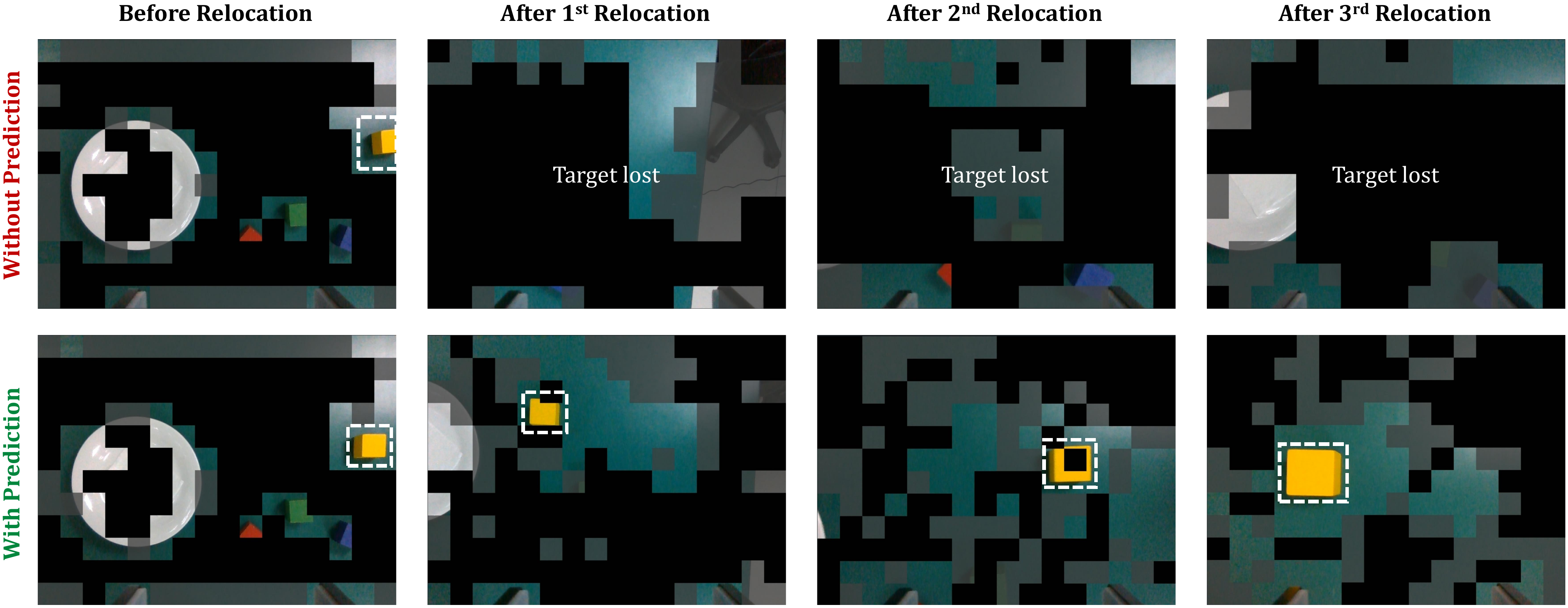}
    \caption{Wrist-view pruning before and after three target relocations. The two rows show separate episodes aligned by task stage. Black and dark gray masks indicate patch and token pruning, respectively. White dashed boxes mark the yellow block where visible.}
    \label{fig:prediction_ablation_wrist}
\end{figure*}

\subsection{Attention Rollout Depth}
\label{sec:supp_rollout}

We vary the attention rollout depth $L$ on $\pi_{0.5}$, with fixed pruning budgets and deterministic Top-$K$ selection ($\tau^{\mathrm T}=0$). Table~\ref{tab:rollout_depth} shows that $L=8$ achieves the highest SR, while all tested depths above eight yield lower SR. We therefore use $L=8$ as the default for JPT-Pruner on $\pi_{0.5}$.

\begin{table}[H]
\centering
\caption{Mean success rate of JPT-Pruner (token-only) on LIBERO as the number of layers used for attention rollout varies.}
\label{tab:rollout_depth}
\scriptsize
\setlength{\tabcolsep}{0pt}
\renewcommand{\arraystretch}{1.08}
\begin{tabular}{@{}*{6}{>{\centering\arraybackslash}p{\dimexpr\columnwidth/6\relax}}@{}}
\toprule
\multicolumn{2}{c}{Rollout depths 1--6} &
\multicolumn{2}{c}{Rollout depths 7--12} &
\multicolumn{2}{c}{Rollout depths 13--18} \\
\cmidrule(lr){1-2}
\cmidrule(lr){3-4}
\cmidrule(lr){5-6}
$L$ & SR (\%) & $L$ & SR (\%) & $L$ & SR (\%) \\
\midrule
1  & 78.90 & 7  & 95.10 & 13 & 88.99 \\
2  & 85.51 & 8  & \textbf{95.38} & 14 & 88.63 \\
3  & 86.22 & 9  & 94.59 & 15 & 86.26 \\
4  & 87.51 & 10 & 93.59 & 16 & 84.87 \\
5  & 89.73 & 11 & 92.60 & 17 & 73.78 \\
6  & 95.00 & 12 & 91.23 & 18 & 76.03 \\
\bottomrule
\end{tabular}
\end{table}

\subsection{Patch Sampling Temperature}
\label{sec:supp_patch_temperature}

We vary the patch sampling temperature $\tau^{\mathrm P}$ on $\pi_{0.5}$, with $L=8$ and $\alpha=0$. Table~\ref{tab:supp_patch_temperature} shows that all tested positive temperatures achieve higher SR than deterministic Top-$K$ selection ($\tau^{\mathrm P}=0$), with the highest SR at $\tau^{\mathrm P}=0.6$. We therefore use $\tau^{\mathrm P}=0.6$ as the default for JPT-Pruner on $\pi_{0.5}$.

\begin{table}[H]
\centering
\caption{Patch sampling temperature sweep. The top row lists $\tau^{\mathrm P}$ values and the bottom row shows the corresponding mean SR.}
\label{tab:supp_patch_temperature}
\scriptsize
\setlength{\tabcolsep}{1pt}
\renewcommand{\arraystretch}{1.08}
\begin{tabular*}{\columnwidth}{@{\extracolsep{\fill}}cccccccc@{}}
\toprule
$\tau^{\mathrm P}$ & 0 & 0.2 & 0.4 & 0.6 & 0.8 & 1.0 & 1.2 \\
\midrule
SR & 94.30\% & 94.54\% & 94.50\% & \textbf{94.75\%} & 94.45\% & 94.60\% & 94.50\% \\
\bottomrule
\end{tabular*}
\end{table}

\subsection{Wrist-View Enhancement Strength}
\label{sec:supp_wrist}

We vary the wrist-view enhancement strength $\alpha$ on $\pi_{0.5}$, with $L=8$ and $\tau^{\mathrm P}=0.6$. Setting $\alpha=0$ disables wrist-view enhancement. Table~\ref{tab:supp_wrist_strength} shows that $\alpha=1$ achieves the highest SR among the tested values. We therefore use $\alpha=1$ as the default for JPT-Pruner on $\pi_{0.5}$.

\begin{table}[H]
\centering
\caption{Wrist-view enhancement sweep. The top row lists $\alpha$ values and the bottom row shows the corresponding mean SR.}
\label{tab:supp_wrist_strength}
\scriptsize
\setlength{\tabcolsep}{2pt}
\renewcommand{\arraystretch}{1.08}
\begin{tabular*}{\columnwidth}{@{\extracolsep{\fill}}cccccc@{}}
\toprule
$\alpha$ & 0 & 1 & 2 & 3 & 4 \\
\midrule
SR & 94.75\% & \textbf{95.21\%} & 94.94\% & 94.84\% & 94.86\% \\
\bottomrule
\end{tabular*}
\end{table}

\subsection{Token Sampling Temperature}
\label{sec:supp_token_temperature}

We vary the token sampling temperature $\tau^{\mathrm T}$ on $\pi_{0.5}$, with $L=8$. Table~\ref{tab:supp_token_temperature} shows that $\tau^{\mathrm T}=1.2$ achieves the highest SR among the tested values. We therefore use $\tau^{\mathrm T}=1.2$ as the default for JPT-Pruner on $\pi_{0.5}$.

\begin{table}[H]
\centering
\caption{Token sampling temperature sweep. The top row lists $\tau^{\mathrm T}$ values and the bottom row shows the corresponding mean SR.}
\label{tab:supp_token_temperature}
\scriptsize
\setlength{\tabcolsep}{1pt}
\renewcommand{\arraystretch}{1.08}
\begin{tabular*}{\columnwidth}{@{\extracolsep{\fill}}cccccccc@{}}
\toprule
$\tau^{\mathrm T}$ & 0 & 0.2 & 0.4 & 0.6 & 0.8 & 1.0 & 1.2 \\
\midrule
SR & 95.38\% & 95.77\% & 95.90\% & 96.19\% & 96.09\% & 96.12\% & \textbf{96.45\%} \\
\bottomrule
\end{tabular*}
\end{table}

\section{Episode-Level Computation}
\label{sec:supp_observations}

We fix $K_{\mathrm T}=64$ and vary $K_{\mathrm P}$ on $\pi_{0.5}$. Table~\ref{tab:observation_counts} reports the mean number of observations per episode for each configuration. As $K_{\mathrm P}$ decreases, patch pruning becomes more aggressive, discarding more visual information and reducing task success rates. Consequently, more observations are required to complete an episode, increasing episode-level computation and offsetting the overall FLOPs savings.

\begin{table}[H]
\centering
\caption{Mean number of observations per episode on $\pi_{0.5}$ across token-only, joint, and patch-only pruning configurations.}
\label{tab:observation_counts}
\scriptsize
\setlength{\tabcolsep}{3pt}
\renewcommand{\arraystretch}{1.08}
\begin{tabular*}{\columnwidth}{@{\extracolsep{\fill}}lccc@{}}
\toprule
Variant & $K_{\mathrm P}$ & $K_{\mathrm T}$ & $N_{\mathrm{obs}}$ \\
\midrule
Token-only & 256 & 64 & 33.27 \\
Joint & 128 & 64 & 35.47 \\
Joint & 96 & 64 & 36.15 \\
Patch-only & 64 & 64 & 41.18 \\
\bottomrule
\end{tabular*}
\end{table}

\section{Additional Real-World Experimental Details}
\label{sec:supp_real_world}

\subsection{Hardware and Policy Fine-Tuning}
\label{sec:supp_real_world_setup}

\noindent\textbf{Robot setup.} We use a UFACTORY xArm 850 with a Gripper G2 and two Intel RealSense D435i cameras, one fixed at the base and one mounted on the wrist. Both cameras capture $640\times480$ RGB images, which we resize while preserving the aspect ratio and pad to $224\times224$. Training uses four NVIDIA A100 GPUs (40\,GB each) on one server, and inference runs on an NVIDIA GeForce RTX 3090 Ti.

\noindent\textbf{Demonstration collection.} We collect 150 demonstrations for each of the Cluttered and Relocation scenes using leader-follower teleoperation, with a Dynamixel leader arm controlling the xArm 850. At 10\,Hz, we record both RGB views and the measured xArm joint and gripper states. For the Relocation scene, we move the yellow block once in 100 demonstrations and twice in the other 50. Each move occurs before grasping, with randomized timing and destination. The operator continues the demonstration by grasping the block at its new location and placing it on the plate.

\noindent\textbf{Policy fine-tuning.} We initialize both policies from \texttt{pi05\_base} and fine-tune all parameters for 30,000 steps with a global batch size of 32. We use the default OpenPI optimizer settings and disable the exponential moving average of model weights. The learning rate warms up to $2.5\times10^{-5}$ over 100 steps, then decays to $2.5\times10^{-6}$ following a cosine schedule. We evaluate the Cluttered scene using its own checkpoint and reuse the checkpoint trained on the Relocation scene for the Static scene and the prediction ablation with three target relocations.

\subsection{Prediction under Repeated Relocation}
\label{sec:supp_prediction_ablation}

In the real-robot ablation in Sec.~\ref{sec:real_world}, the target is repeatedly relocated, whereas objects remain stationary before interaction in simulation. We therefore use larger $9\times9$ search windows for both patch and token matching in both views.

Figure~\ref{fig:prediction_ablation_wrist} compares wrist-view pruning in two separate episodes aligned by task stage. Both settings retain the yellow block before relocation. After each move, most of the target remains visible in the retained regions with prediction, whereas disabling prediction causes the target to be pruned away. The corresponding videos, \texttt{w\_prediction.mp4} and \texttt{wo\_prediction.mp4}, are provided as ancillary files.

\end{document}